%% file: main.tex
\def\namedpreprint{1}
\documentclass[10pt]{article}
\ifdefined\namedpreprint\usepackage[preprint]{tmlr}\else\usepackage{tmlr}\fi
\usepackage{amsmath,amssymb,graphicx,booktabs,tabularx,array,placeins}
\usepackage[hyphens]{url}
\usepackage[hidelinks]{hyperref}
\newcolumntype{Y}{>{\raggedright\arraybackslash}X}
\newcommand{\paperTitle}{When Early Gains Mislead: Distributional Warmup, Checkpoints, and the Risk of Choosing a Training Regime}
\title{\raggedright When Early Gains Mislead: Distributional Warmup, \mbox{Checkpoints}, and the Risk of Choosing a Training Regime}
\hypersetup{pdftitle={\paperTitle}}
\ifdefined\namedpreprint\input{authors}\else\author{}\fi
\begin{document}
\maketitle
\input{article}
\input{results}

\input{references}
\end{document}

%% file: authors.tex
\author{Aleksandr M. Shtraukh-Adamsky \email Correspondence: alogin7@yandex.ru \AND Vladimir M. Adamsky \AND Irina G. Voloshina}
\hypersetup{pdfauthor={Aleksandr M. Shtraukh-Adamsky; Vladimir M. Adamsky; Irina G. Voloshina}}

%% file: article.tex
\begin{abstract}
Distributional warmup assigns random learning rates to network parameters for the first few epochs. Does a head start survive in the model we actually select? On tabular regression tasks we compare early, final, and validation-selected checkpoints. With rectified Adam (RAdam), tuned schemes reproducibly reduced early error relative to two shared-rate controls on fresh repetitions of familiar tasks; we did not establish a mean advantage at the final epoch. With Adam, a fixed gamma scheme beat the linear warmup of Ma and Yarats on some new tasks. In one test, a few large losses outweighed a majority of wins. To isolate the variation across parameters, we gave every parameter the mean of the same sampled rates, keeping warmup duration and the switch unchanged. Neither of two prespecified tests established a mean advantage over this control at validation-selected checkpoints. The larger test (75 tables) required beating both controls. Only the comparison with linear warmup passed, and its favorable mean depended on rare training failures. A short probe for choosing between linear warmup and a lower constant rate likewise did not establish a mean improvement at equal cost. An open question is whether useful starts can be recognized early enough to justify the risk and cost of trying them.
\end{abstract}
\begingroup\renewcommand{\thefootnote}{*}\footnotetext{OpenAI's ChatGPT and Codex assisted with experimental and analysis code, interpretation of outputs, drafting, translation, and preparation of the publication materials.}\endgroup

\section{Introduction}

Training curves can cross. One regime reduces prediction error more quickly; another starts slowly but produces the better model at the end. Looking only at the first few epochs (passes through the training data) can make the early leader look like the better way to train. The head start is real. The question is whether it survives in the model we will use.

We started by looking for an optimizer that would give different parameters different random learning rates. A learning rate (LR) scales the change made to a parameter in an update. Each scalar weight and bias received its own rate, initially for the entire run. In exploratory experiments there were occasional improvements but no consistent final-epoch advantage over tuned Adam and AdamW. The gain often came early. We therefore kept the sampled rates only for the initial epochs and then switched to a conventional optimizer. We call this time-limited intervention \emph{distributional warmup}.

\begin{figure}[htbp]\centering
\includegraphics[width=.94\linewidth]{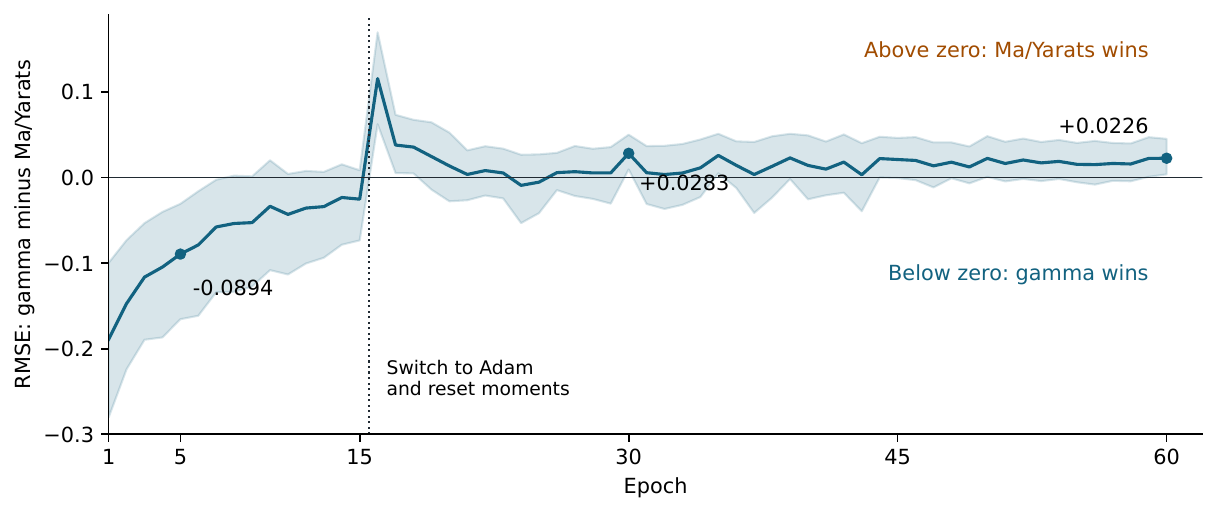}
\caption{The early leader falls behind. Root mean squared error (RMSE) of gamma minus that of Ma/Yarats; negative values favor gamma. The two architectures and three seeds are averaged within each of 20 tasks. The shaded band is a pointwise 95\% interval, not a simultaneous test across epochs. The mark after epoch 15 denotes the switch to Adam with a state reset; the curve does not establish that the switch caused the crossing.}\label{fig:cross}
\end{figure}

Adam without warmup is not the only relevant comparison. Ma and Yarats propose a simple alternative: every parameter uses the same rate, which rises linearly for a duration determined by an Adam parameter rather than tuned for the task \citep{r4}. Figure~\ref{fig:cross} compares that schedule with rates sampled from a gamma distribution (the \emph{gamma scheme}). Its early mean advantage reverses by the end of training.

A comparison with Ma/Yarats does not tell us whether the spread of rates itself helps. For that we need a second control: give every parameter the mean of the very same draws and keep the warmup duration, switch, and optimizer reset unchanged. We call this the \emph{scalar twin}: one shared number replaces a set of different rates. Ma/Yarats tests the scheme against a simple alternative; the twin separates the spread from the average rate assigned to the network.

Parameter-specific learning rates are not new. ALRAO samples rates for neural-network components throughout training \citep{r1}; LeRaC temporarily assigns different rates to different layers \citep{r2}; Dynamic Random Distribution Learning Rate varies the distribution during training \citep{r20}. Synaptic diversity has also motivated heterogeneous learning rates \citep{r21}. RAdam changes Adam's early updates by rectifying an unstable adaptive step size \citep{r3}; Ma and Yarats examined what a simple linear warmup can achieve with Adam \citep{r4}. Our question concerns the checkpoint at which a gain is measured and whether it survives replacing different rates by their common mean.

Even a good early model must be saved at the right time. AutoWU uses the loss curve to decide when to end a global warmup \citep{r5}. Learning-curve prediction and resource allocation help decide which runs to continue \citep{r6,r7,r8,r9,r10,r11}. Schedule search and hypergradient methods take a broader view of adaptation \citep{r12,r13,r14,r18,r19}. We ask a narrower question: after a short probe, can we tell which start is worth continuing? The cost includes the probes we discard.

We distinguish exploratory findings from tests fixed in advance on new seeds or new tasks. With RAdam, tuned schemes reduced early error again on fresh repetitions of familiar tasks. With Adam, a fixed gamma scheme won on some new tasks after validation selection, but winning more often did not guarantee a lower mean error. Neither a mean advantage over the twin at that checkpoint nor a mean benefit from choosing a regime after a probe at equal cost was established. We therefore measure how often a regime wins, by how much, and at what risk.

\section{Methods}
\subsection{Data, models, and error}
In tabular regression the target is a numerical value. We center and scale it using the mean and standard deviation of the training portion of each task. RMSE is therefore expressed in units of the training target's standard deviation. For regime $A$ and control $B$, we report $\Delta(A,B)=\mathrm{RMSE}(A)-\mathrm{RMSE}(B)$. A negative value favors $A$; a positive value favors the control. Paired runs share the task, architecture, initial weights, data split, and batch order. A seed initializes the random generators for a repetition.

Training data update the weights; validation data choose the model; test data evaluate the chosen model. Ordinary random splits use 60/20/20 percent. Where appropriate we preserve groups, time order, or published splits. Preprocessing is fitted on training data only, and we use at most 3,000 observations per task. The two architectures are a fully connected network with hidden layers of 64 and 32 units, and a width-64 residual network with two blocks. Batch size is 64; each full run lasts 60 epochs. The supplement describes the numerical, categorical, string, and domain-specific features.

\subsection{Random rates and their exact control}
Unlike a gradual increase in a shared LR, our warmup keeps its initial rates fixed. In the main fixed scheme each scalar weight or bias receives a draw $Z_i\sim\mathrm{Gamma}(k=4,\theta=0.0015)$, with shape $k$ and scale $\theta$. We assign $\eta_i=\min(0.03,\max(10^{-5},Z_i))$. The limits apply to the assigned rate, not to the magnitude of the weight update.

These rates are used for 15 epochs. Before epoch 16, we retain the weights but replace the local optimizer with a fresh Adam with $\mathrm{LR}=0.03$, $\beta_1=0.9$, $\beta_2=0.999$, and $\epsilon=10^{-8}$. Adam starts accumulating its first and second gradient moments anew. This reset is part of the treatment; not every control performs it.

To remove only the spread of assigned rates, we compute $\bar\eta=P^{-1}\sum_{i=1}^{P}\eta_i$, where $P$ counts individual scalar parameters, and give every parameter $\bar\eta$. The twin uses the realized, clipped draws, not the theoretical mean of the distribution. It shares the initial Adam implementation, the 15-epoch duration, the switch to 0.03, and the moment reset. The means matched in all 450 pairs in the broad test. Matching assigned rates in the mean does not make the ensuing training paths identical: once the weights diverge, so may gradients and updates.

The RAdam experiments instead use recipes chosen for task--architecture pairs. The first control ramps a shared rate linearly by epoch to the target, with starting multiplier and duration selected separately from the distributional recipe. The second keeps the shared rate at the mean local LR of that recipe during warmup. Both then use the target LR and reset RAdam's state. This tests a tuned portfolio of recipes, not the fixed gamma scheme on Adam; we do not pool the two optimizers.

\subsection{Shared-rate controls and checkpoint selection}
We implement Ma/Yarats using $a_t=\min(1,t/W)$, multiplying the base LR at optimizer step $t$, with $W=\lceil 2/(1-\beta_2)\rceil$. With $\beta_2=0.999$, warmup lasts 2,000 updates. An update processes one batch; the number of updates per epoch depends on the data. In the fixed-gamma experiments, Ma/Yarats uses one Adam throughout. The later decision rule applies the same schedule to RAdam and is not another test on Adam.

Could merely using a smaller rate suffice? In 72 earlier Ma/Yarats runs we recorded the fraction of the base rate reached at the end of epoch 60. Its average was 44.5\%. Our \emph{constant} control uses that fraction, 0.445, from the first update to the last. It is an endpoint reference from earlier runs, not the time average of Ma/Yarats in the current run.

Another control increases the rate linearly so that its mean \emph{over updates} in 60 epochs is also 0.445 times the base rate. These two alternatives compare constant and increasing rates at the same time average. Neither exactly reproduces gamma warmup. Adam without warmup is an additional reference.

A checkpoint is the model saved at an epoch. We compare a prespecified early epoch, the last epoch, and the first checkpoint attaining the lowest validation RMSE. The latter is evaluated on the test split, which was not used for selection. Training already ran to epoch 60: validation selection protects the evaluation but does not save compute. The checkpoint with the lowest \emph{test} error is reported only as an oracle diagnostic: choosing it would require knowing the test answers.

\subsection{Units of evidence and risk}
Fresh seeds on a familiar task test whether a tuned result recurs; new tasks test a fixed recipe without retuning. Development results had already informed hypotheses. For the held-out tests we fixed the tasks, regimes, primary contrasts, checkpoint rule, and success criteria before training. Table~\ref{tab:design} distinguishes the units to which these tests apply.

\begin{table}[htbp]\centering\small
\caption{Evidence blocks, not one pooled sample. A pair compares two regimes on the same task, architecture, and seed. Replications do not create more tasks. Constant denotes the shared multiplier 0.445.}\label{tab:design}
\begin{tabularx}{\linewidth}{@{}Y l Y r Y@{}}\toprule
Test & Optimizer & Averaging unit & Pairs$^{a}$ & Outcome\\\midrule
Tuned portfolio, fresh seeds & RAdam & 16 tasks & 640 & Early and final error\\
Fixed gamma, new tasks & Adam & 20 tasks & 120 & Primarily validation selection\\
Fixed gamma, three strata & Adam & 55 origins from 75 tables & 450 & Both primary contrasts\\
Ma/constant rule, new tasks & RAdam & 24 tasks & 144 & Quality, risk, and probe cost\\\bottomrule
\end{tabularx}\\[-1pt]\raggedright\footnotesize $^{a}$Matched run pairs per comparison.
\end{table}

For the tests on 16, 20, and 24 tasks, we first average paired differences over architectures and seeds within a task. We then average over tasks and obtain confidence intervals by resampling tasks with replacement (a cluster bootstrap). An additional hierarchical interval also resamples runs within a task. This checks sensitivity to how uncertainty is calculated rather than replacing the main interval. An interval crossing zero allows either direction of the mean difference.

The broad test has three strata: 16 ordinary tables, 40 STRABLE string-feature tables from 20 sources, and 19 domain-specific tables from chemistry, pharmacology, and materials science. We first average related STRABLE tables within their source. The resulting 55 units of origin are either individual tables or groups of related tables. We average within each stratum and give the three strata equal weight. This prespecified mean is not an unweighted mean of 75 tables; the grouping does not guarantee independence of all 55 origins.

Success requires beating \emph{both} Ma/Yarats and the exact twin: in each comparison the mean difference and the upper confidence limit must be negative. We use 97.5\% intervals to adjust for two contrasts. Negative means in all three strata are a separate consistency check, not part of the joint criterion. Omitting origins one at a time, combining them into coarser units, and changing the measurement scale are retrospective sensitivity analyses.

Of 76 planned tables, one materials task was technically unusable: the featurizer could not process a pseudo-element in a chemical formula. We removed the whole task, including its successful runs, rather than only the failed repetition. This left $75\times2\times3\times6=2{,}700$ runs (tables, architectures, seeds, and regimes). The supplement documents the exclusion and completeness checks.

A mean across tasks does not quantify the risk to one run. We count the fraction of task--architecture--seed pairs with $\Delta>0$ and report the 95th percentile of $\max(\Delta,0)$, denoted p95 degradation. Wins count as zero; the percentile can be small even when a few losses are large. For the decision rule we also examine the percentile among losses alone and the maximum. Medians and trimmed means are additional descriptions, not replacements for the primary mean.

\subsection{The choice after a probe and its cost}
The frozen rule compares Ma/Yarats and constant 0.445, both on RAdam. Each trains for five epochs. A ridge regression (a regularized linear model) uses architecture and four features of whole-network updates. These describe the ratio of the update norm to the weight norm: its acceleration, difference between endpoints, last slope, and relative improvement. The rule takes constant when the predicted RMSE difference, constant minus Ma/Yarats, is at most $-0.005$; otherwise it keeps Ma/Yarats. Model, features, and threshold were chosen on development data and fixed before testing on 24 new tasks. No LR-segment features enter this rule.

One epoch of one branch is one epoch-equivalent. Two probes followed by continuing the chosen branch to epoch 60 cost $2\times5+(60-5)=65$ epoch-equivalents. At a total budget of 60 the selected branch can only reach epoch 55. We reconstructed that comparison retrospectively from saved curves; it is not a separately trained held-out test.

%% file: results.tex
\section{Early gains and the model that gets selected}

After task-specific tuning, distributional schemes with RAdam reproducibly lowered error early in training. On 16 familiar tasks with 20 fresh seeds, mean RMSE over the first ten epochs was lower than with scalar warmup and reset: $\Delta=-0.06674$, 95\% task interval $[-0.07527,-0.05939]$. Against the control using the mean local rate the difference was $-0.1763$ $[-0.2050,-0.1468]$. Both early contrasts favored the tuned scheme on every task after averaging repetitions.

This gain had an upfront cost. For 28 of 32 task--architecture pairs, five development seeds were used to select among 65 candidates. The selection objective gave equal weight to mean validation error over epochs 1--10 and error at epoch 60. Configurations were ranked first by the number of development-seed wins and then by mean objective. The four remaining pairs, from two tasks, received a prespecified fallback gamma recipe. All 32 configurations were frozen before the fresh repetitions. Searching the 28 pairs cost 9,100 runs or 546,000 epoch-equivalents, excluding the fallback pairs.

\begin{figure}[htbp]\centering
\includegraphics[width=.94\linewidth]{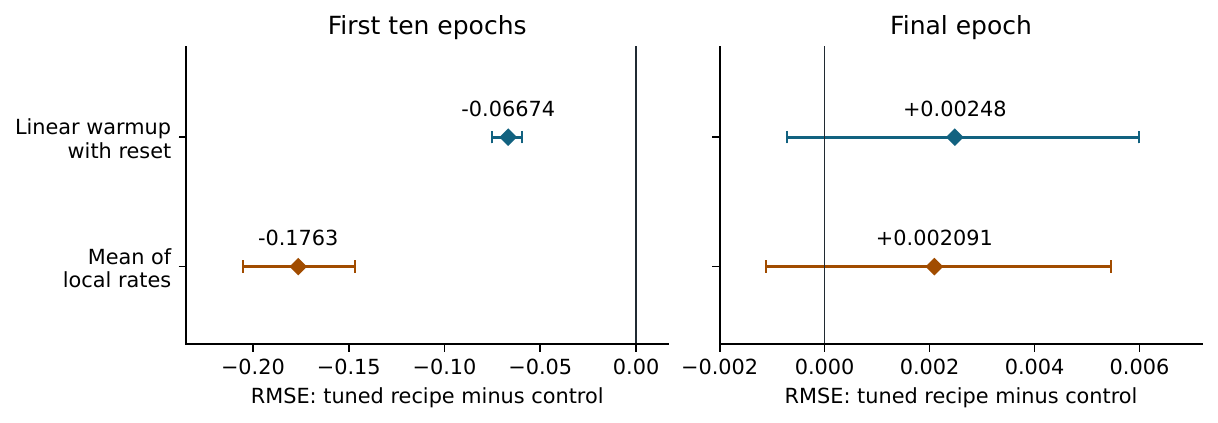}
\caption{An early advantage does not establish a final-epoch advantage. Left of zero favors the tuned RAdam scheme; right favors the indicated shared-rate control. Points and 95\% intervals use 16 tasks, each with two architectures and 20 new seeds. The panels have different scales. Of 32 task--architecture pairs, 28 were tuned individually and four used a fallback.}\label{fig:radam}
\end{figure}

At the final epoch the tuned RAdam schemes had slightly \emph{higher} mean error than the linear warmup with reset ($+0.002480$) and the shared mean local rate ($+0.002091$). Both task intervals included zero. Figure~\ref{fig:radam} separates early from final error. Fresh seeds confirmed the early effect on familiar tasks, not transfer of a single recipe to an unknown task.

A single fixed scheme with Adam also got off to a fast start on new tasks, but the ranking changed. On 20 tasks tested under a prespecified protocol, gamma had lower mean error than Ma/Yarats at epoch five ($-0.08944$); at the last epoch Ma/Yarats had lower error ($+0.02260$, gamma minus Ma/Yarats). Epoch five was a prespecified secondary endpoint; the validation-selected model was primary. Ma/Yarats itself was worse than Adam without warmup at epoch five ($+0.07575$) but better at the last epoch ($-0.01826$). Its slow start was not an overall loss.

Validation selection can retain a good early model. Here it did not establish a mean advantage over Ma/Yarats: gamma won on 17 of 20 tasks, but its three losses outweighed the wins. Mean error was lower for Ma/Yarats (difference $+0.005797$, interval $[-0.009661,+0.02515]$). Table~\ref{tab:epochs} shows the change across checkpoints on exactly the same runs, with intervals resampling tasks and, for sensitivity, repetitions within tasks.

\begin{table}[htbp]\centering\small
\caption{Same runs, different checkpoints. Negative differences favor gamma; positive differences favor the control. Means use 20 tasks, averaging two architectures and three seeds per task. Test error is evaluated at the indicated checkpoint. Validation selection is primary; epochs 5 and 60 are additional comparisons. The twin assigns every parameter the mean of gamma's realized rates.}\label{tab:epochs}
\resizebox{\linewidth}{!}{\begin{tabular}{@{}llrllr@{}}\toprule
Control & Checkpoint & Mean $\Delta$ & 95\% task CI & 95\% hierarchical CI$^a$ & Gamma wins\\\midrule
Ma/Yarats & Epoch 5 & $-0.08944$ & $[-0.1655,-0.03067]$ & $[-0.1719,-0.02844]$ & 13/20\\
Ma/Yarats & Validation & $+0.005797$ & $[-0.009661,+0.02515]$ & $[-0.01158,+0.03547]$ & 17/20\\
Ma/Yarats & Epoch 60 & $+0.02260$ & $[+0.003745,+0.04525]$ & $[-0.000081,+0.04847]$ & 6/20\\
Exact twin & Epoch 5 & $-0.004361$ & $[-0.008437,-0.000497]$ & $[-0.009623,+0.000634]$ & 13/20\\
Exact twin & Validation & $+0.002365$ & $[-0.006147,+0.01396]$ & $[-0.008104,+0.02019]$ & 11/20\\
Exact twin & Epoch 60 & $+0.002540$ & $[-0.007934,+0.01449]$ & $[-0.01267,+0.01986]$ & 13/20\\\bottomrule
\end{tabular}}\\\raggedright\footnotesize $^a$Sensitivity analysis. CI: confidence interval.
\end{table}

The development results on RAdam varied with task composition. Where related FRI tasks predominated, gamma had lower mean validation-selected test error than both Ma/Yarats and the lower constant rate. Neither advantage was established on a more balanced OpenML set: both intervals crossed zero, and the sign against Ma/Yarats depended on architecture. In the 20-task held-out Adam test, retrospectively giving the OpenML-reserve, TabArena, and UCI collections equal weight also produced intervals crossing zero.

\section{What remains at the same mean rate?}
At epoch five in the 20-task test, gamma had lower error than the linearly increasing control that averaged 44.5\% of the base rate over updates. Against a constant 44.5\%, the interval included zero. At validation-selected checkpoints neither comparison established a mean advantage for gamma.

Those comparisons do not yet answer whether \emph{different parameters} benefit from different rates. Instead of averaging over time, we now average over parameters of the same network. In one run each parameter receives a gamma draw; in its paired twin, all receive the mean of those draws. Duration, switch to a shared rate, and Adam state reset are identical. We subtract the control's RMSE from gamma's: negative favors gamma; positive favors the control.

At epoch five, gamma's mean error was slightly lower than the twin's on the 20 new tasks ($-0.004361$). The task interval was below zero, but the additional hierarchical interval reached $+0.000634$. When each regime selected its checkpoint by validation, the twin's mean error was slightly lower ($+0.002365$); the interval allowed either ordering.

Before the broader test, we required the same fixed gamma scheme to beat \emph{both} Ma/Yarats and the twin at validation-selected checkpoints. There were 75 tables, 55 units of origin, and 450 matched runs per contrast, with equal weight for each of the three strata. The joint criterion failed. Superiority over the exact twin was not established, although the individual comparison with Ma/Yarats passed.

Rare failures acted in opposite directions in the two tests. In the 20-task test it was gamma's large losses that outweighed its more frequent wins. In the broad test it was extremely large errors of the controls on one table that made the mean strongly favor gamma. Across six regimes, all 14 selected checkpoints with RMSE above 10 came from the World Resources Institute table. In the influential paired runs, Ma/Yarats and the scalar twin had far larger errors than gamma. This is why the following means are orders of magnitude larger than the typical difference.

On the full pool the mean error was lower for gamma than for the twin: the equal-stratum difference was $-1313$, with gamma winning in 28 of 55 origins. But the 97.5\% interval $[-5251,+0.006674]$ allows the reverse ordering. The observed mean advantage over the twin does not establish superiority.

The mean also favored gamma against Ma/Yarats ($-5790$, 38 of 55 origins). Here even the upper 97.5\% confidence limit remained below zero ($-7.20\times10^{-5}$), meeting the individual criterion. The large magnitude reflects rare Ma/Yarats failures on the World Resources Institute table. Passing this comparison does not imply beating both controls.

The risk to a single run looks different. Across 450 pairs the median difference against Ma/Yarats was only $-0.005764$, the loss fraction 40.44\%, and p95 degradation 0.06019. Against the twin the median was $-0.000388$ and p95 degradation 0.06400. These refer to runs; the means above refer to grouped origins.

\begin{figure}[htbp]\centering
\includegraphics[width=.96\linewidth]{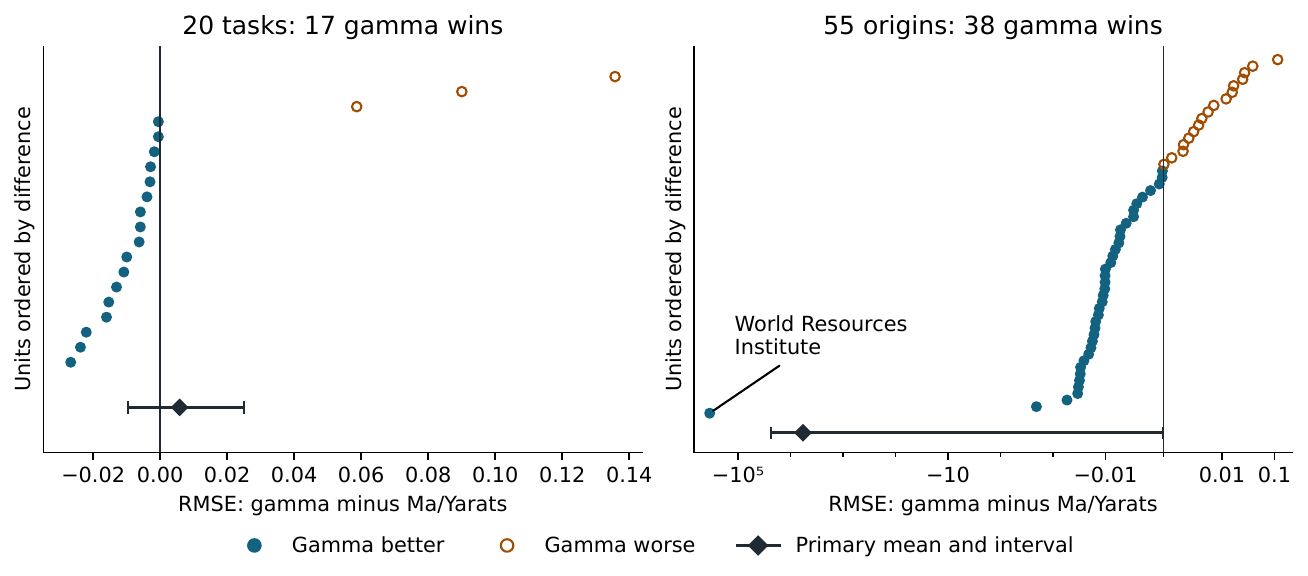}
\caption{Rare losses pull the mean in opposite directions. Test RMSE of gamma minus Ma/Yarats at validation-selected checkpoints; negative favors gamma. Left: gamma wins on 17 of 20 tasks but the mean difference is positive. Right: an extreme win among 55 origins. Points are tasks or origins; diamonds are primary means with 95\% (left) or 97.5\% (right) intervals. The right mean equally weights strata, not points. Its axis is linear within $\pm0.01$ and logarithmic beyond. The panels use different scales and are not pooled.}\label{fig:tails}
\end{figure}

The tails in Figure~\ref{fig:tails} have a practical interpretation: winning on most tasks need not mean winning on average. Conversely, a mean advantage can depend on one table. Win frequency and magnitude therefore need to be read together, with the weighting scheme in view.

The extreme failure falls in STRABLE. Intervals against Ma/Yarats cross zero in the ordinary and domain-specific strata; those against the twin cross zero in all three. The supplement gives the stratum-specific estimates.

\begin{figure}[htbp]\centering
\includegraphics[width=.94\linewidth]{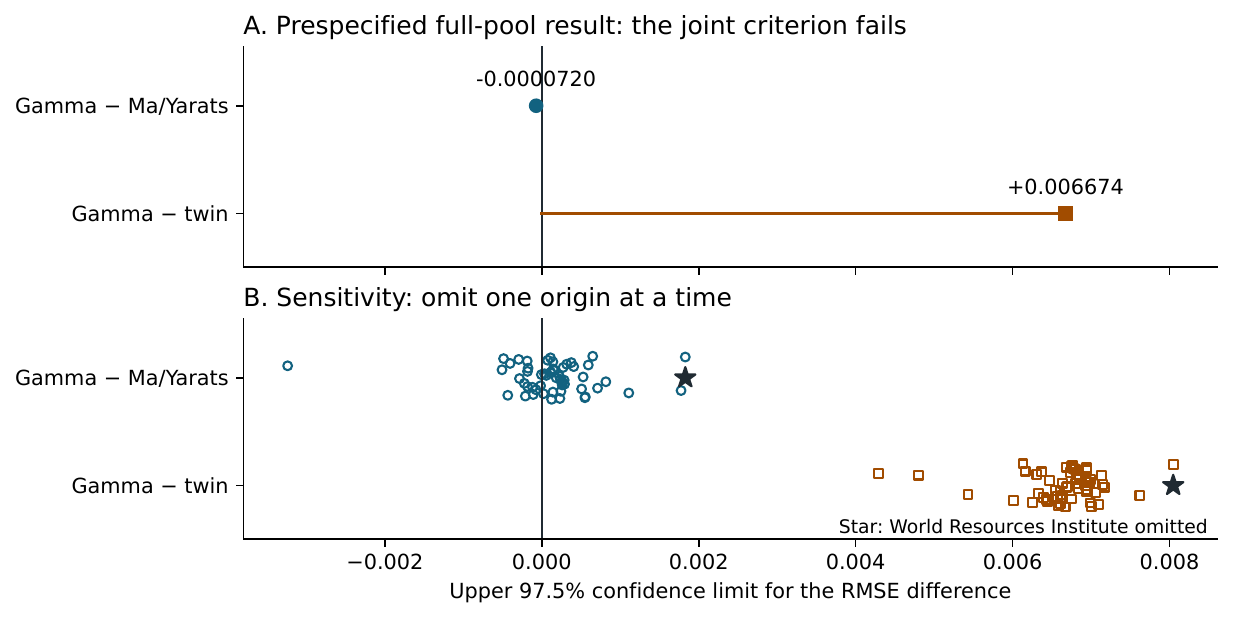}
\caption{The twin comparison prevents a joint success. The plotted quantity is the \emph{upper limit}, not the mean, of a 97.5\% interval for gamma minus control. Only a limit left of zero supports gamma under the criterion. A: prespecified means across 55 origins with equally weighted strata; both contrasts must pass. B: retrospective omission of each origin, 55 times per contrast; the star omits World Resources Institute. Omissions do not replace the primary result.}\label{fig:joint}
\end{figure}

As a retrospective check, omitting World Resources Institute leaves gamma with lower mean error than Ma/Yarats ($-0.007598$) but a 97.5\% interval crossing zero ($[-0.01886,+0.001829]$). Against the twin, the mean now slightly favors the twin ($+0.001126$; $[-0.005450,+0.008047]$). Omitting each origin in turn leaves the individual criterion satisfied in 18 of 55 recalculations against Ma/Yarats and none against the twin (Figure~\ref{fig:joint}). Coarser grouping by origin also gives intervals crossing zero for both contrasts; the supplement gives the grouping and estimates.

\section{Can a probe guide a choice at acceptable risk?}
So far we have compared regimes themselves. Now we ask whether a short trial can tell us which to continue. During development we examined task metadata, training and validation curves, update sizes, and groups of parameters at different initial LR quantiles. Features describing low- and high-rate groups sometimes filtered out risky choices. But on a source not used to fit the rule, it either stopped choosing distributional regimes or the interval for its mean difference crossed zero. A useful risk signal is not yet a reliable rule for choosing a distribution on new data.

\emph{Gamma is not an option in the held-out test of the rule.} We compare always using Ma/Yarats with choosing between Ma/Yarats and the lower constant rate after a probe, both on RAdam. The rule uses whole-network update features. On 24 new tasks it took constant in 39 of 144 decisions and retained Ma/Yarats in 105. At 65 epoch-equivalents its mean error was slightly lower than always using Ma/Yarats ($-0.0005753$); the 95\% task interval $[-0.002071,+0.0009070]$ did not establish a mean advantage. Individual decisions were worse in 8.33\% of cases and their unconditional p95 degradation was 0.001921.

That small p95 does not bound the rare losses. Keeping Ma/Yarats often gives an exact zero difference. Among the 12 losses alone the 95th percentile was 0.04885 and the maximum 0.05319. Always taking constant had a more favorable mean but lost in 40.97\% of runs, with p95 degradation 0.02247. Table~\ref{tab:policy} separates task means, per-decision risk, and cost.

\begin{table}[htbp]\centering\small
\caption{Mean over 24 tasks, risk over 144 individual decisions. Every row compares with always using Ma/Yarats on RAdam. Negative $\Delta$ favors the row, positive favors Ma/Yarats. Loss fraction, p95 of $\max(\Delta,0)$ and rate of selecting constant refer to task--architecture--seed decisions. Cost includes discarded probes.}\label{tab:policy}
\resizebox{\linewidth}{!}{\begin{tabular}{@{}lrlrrrr@{}}\toprule
Policy & Mean $\Delta$ & 95\% task CI & Losses & p95 & Constant & Epoch-equiv.\\\midrule
Ma/Yarats & 0 & $[0,0]$ & 0 & 0 & 0 & 60\\
Always constant 0.445 & $-0.004012$ & $[-0.01119,+0.001448]$ & 40.97\% & 0.02247 & 100\% & 60\\
Probe: Ma/Yarats or constant & $-0.0005753$ & $[-0.002071,+0.0009070]$ & 8.33\% & 0.001921 & 27.08\% & 65\\
Same rule, equal budget$^a$ & $+0.001460$ & $[-0.001084,+0.004658]$ & 17.36\% & 0.01757 & 27.08\% & 60\\\bottomrule
\end{tabular}}\\\raggedright\footnotesize $^a$Retrospective reconstruction from saved curves, not a second held-out run.
\end{table}

Holding total work to one Ma/Yarats run leaves fewer epochs for the chosen branch. At 60 epoch-equivalents in the retrospective reconstruction, Ma/Yarats had the slightly lower mean error (rule minus Ma/Yarats $+0.001460$); again the interval included zero. The rule's p95 degradation rose to 0.01757, above the prespecified bound of 0.015. Deciding which run to continue is part of the cost of obtaining the selected model.

\section{Discussion}
Distributional warmup produced a reproducible early gain where recipes had been tuned for familiar tasks. The RAdam result concerns the first ten epochs and fresh seeds, not the final model or an unknown task. It matters if error early in training is itself the objective. If the goal is a model to deploy, its quality needs a separate test. Upfront tuning might pay off for a repeatedly solved task, but cannot be left out of the cost.

Individual wins do not tell us in advance where the spread of rates will help. In two held-out tests of a fixed gamma scheme with Adam, validation selection did not establish a mean advantage over its mean-rate control. This is neither evidence of equivalence nor a rejection of all distributions. Comparing gamma with Ma/Yarats changes the mean rate, its time course, and the switch; the twin removes some of these differences. Our experiments compare outcomes rather than identifying a mechanism for the early gain. Mechanistic accounts, as in other work on warmup \citep{r15,r16,r17}, require separate tests.

Validation data can recover a good early model without looking at test answers. Recovering a checkpoint after training ends is not the same as stopping in time to save compute. A decision to stop has to be made without the future curve. The same accounting applies to the 9,100 tuning runs and to both short probes. Running branches in parallel saves elapsed time, not total work.

Rare failures raise two questions: would the mean persist in a different mix of tasks, and how bad could one run be? Omitting or reweighting sources explores the former; loss frequency and error magnitude address the latter. Discarding a failure solely because it drives the mean would change the rules after seeing the result. We therefore retain the prespecified analysis and report alternative descriptions separately.

The evidence is limited to tabular regression, two small fully connected architectures, Adam and RAdam, and training for up to 60 epochs. Sources are not a random sample of all tabular problems, and an origin may comprise one or several tables. The equal-cost rule was reconstructed from recorded curves. Recommending a single scheme on an unknown task requires evidence for the selected checkpoint against a control using the same mean rate. Early performance on familiar tasks cannot substitute for that test. Available time and compute limited the scope of the study.

A useful next question is whether the start of training can identify a regime worth continuing at acceptable risk. The reproducible early gain after tuning and the improvements on some new tasks give grounds for pursuing it. We have not established that such cases can be recognized without seeing the rest of the curve. A prospective test needs new tasks, selected-model quality, the risk of large losses, and the full cost of the probes.

\section{Conclusion}
With RAdam, distributional warmup gave a reproducible head start after tuning on familiar tasks. On some new tasks a fixed gamma scheme with Adam improved the validation-selected model relative to a shared rate equal to its mean, but a mean advantage was not established. Win frequency, average effect, and risk of large losses answer different questions. A fast start is best judged by the model ultimately selected and the full cost of obtaining it, not by the first epochs alone.
\FloatBarrier